\pdfoutput=1
\documentclass[10pt,twocolumn,letterpaper]{article}
\usepackage[T1]{fontenc}
\usepackage{times,graphicx,amsmath,amssymb,booktabs}
\usepackage[dvipsnames]{xcolor}
\usepackage[numbers,sort&compress]{natbib}
\usepackage[format=plain,labelsep=period,font=small]{caption}
\usepackage{enumitem}
\setlist[itemize]{noitemsep,leftmargin=*,topsep=0pt}
\usepackage[hyphens]{url}
\definecolor{linkblue}{rgb}{0.21,0.49,0.74}
\usepackage[pagebackref,breaklinks,colorlinks,allcolors=linkblue]{hyperref}
\usepackage{orcidlink}

\makeatletter
\renewcommand{\@maketitle}{%
  \newpage\null\vskip .375in
  \begin{center}
    {\Large\bfseries \@title\par}
    \vspace{12pt}
    {\large \@author\par}
    \vspace{12pt}
  \end{center}%
}
\renewcommand{\section}{\@startsection{section}{1}{\z@}%
  {-10pt plus -2pt minus -2pt}{7pt}{\normalfont\large\bfseries}}
\renewcommand{\subsection}{\@startsection{subsection}{2}{\z@}%
  {-8pt plus -2pt minus -2pt}{5pt}{\normalfont\fontsize{11}{13}\selectfont\bfseries}}
\renewcommand{\@seccntformat}[1]{\csname the#1\endcsname.\enspace}
\makeatother

\renewenvironment{abstract}
  {\par\centerline{\large\bfseries Abstract}\vspace{12pt}\noindent\itshape\ignorespaces}
  {\par\vspace{12pt}}
\usepackage[scaled=0.92]{helvet}

\newcommand{\paperauthor}[4]{%
  \mbox{\hypertarget{#2}{#1}\textsuperscript{#3}\kern.12em
        \raisebox{.35ex}{\orcidlink{#4}}}%
}

\newcommand{\papertitle}{Image Detail Lets Models Read What a Table Would Say}
\title{\papertitle}
\author{%
  \begin{tabular}{@{}c@{}}
    {\fontsize{12}{14}\selectfont\bfseries
     \paperauthor{Satwik Sai Prakash Sahoo}{Satwik_Sai_Prakash_Sahoo1}{3}{0009-0002-1943-9323},\enspace
     \paperauthor{Bibhor Puhan}{Bibhor_Puhan2}{1}{0009-0007-0562-7258},\enspace
     \paperauthor{Shubhankar Mahanta}{Shubhankar_Mahanta1}{1}{0009-0006-7314-6627}}\\[3pt]
    {\normalfont\fontsize{10}{11}\selectfont
      \textsuperscript{1}\,Siksha \textquoteleft O\textquoteright{} Anusandhan, Bhubaneswar, India}\\[-1pt]
    {\normalfont\fontsize{10}{11}\selectfont
      \textsuperscript{3}\,Odisha University of Technology and Research, Bhubaneswar, India}
  \end{tabular}%
}
\date{}
\hypersetup{
  pdftitle={\papertitle},
  pdfauthor={Satwik Sai Prakash Sahoo, Bibhor Puhan, Shubhankar Mahanta}
}

\begin{document}
\maketitle
\raggedbottom

\begin{abstract}
A vision-language model can be presented with either a higher quality image or a reasoning prompt when answering a chart-related question. Both increase the computational cost of inference, so it is important to understand whether the reasoning can overcome any loss in detail. Usually a higher quality image will increase the number of visual tokens, and reasoning prompts change the input, so the two effects are mixed. We therefore use blurred images to keep the number of visual tokens constant, pair each reasoning procedure with its own prompt that generates no text and score every answer with the same yes/no scorer. On three open models (Qwen3-VL-8B, InternVL3.5-8B and Gemma 3 12B) and two chart benchmarks (PlotQA and ChartBench), detail was consistently beneficial. However, the benefit of reasoning differed depending on the model and type of question, with reasoning helping more on the sharper image for some types and on the blurrier one for others. The benefit of a higher quality image is that it allows the model to read the data, but this is mostly negated by including the true data table in the prompt. For example, Qwen3-VL's accuracy on PlotQA rose from 85.03\% on the blurriest image to 87.37\% on the sharpest with the table, compared to 77.41\% to 87.24\% without. With the table, step-by-step reasoning also no longer benefits from detail. On PlotQA, the table only works if it is included fully. If the table only includes the names or only the values then Qwen3-VL and InternVL still rely mostly on detail. This suggests that the benefit of a higher quality chart is that the model can read which number goes with which label rather than reasoning about the numbers.
\end{abstract}

\begin{figure}[t]
\centering
\includegraphics{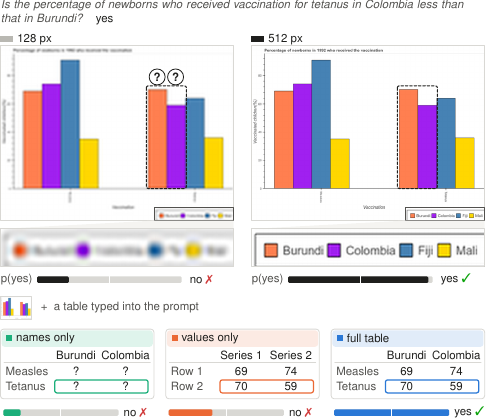}
\caption{One PlotQA question at 128 and 512\,px. Blurred, the legend no longer shows which bar is Burundi, and Qwen3-VL-8B answers no; sharp, it answers yes. A typed table rescues the blurred chart only with both names and values. Bars show p(yes).}
\label{fig:teaser}
\end{figure}

\begin{figure*}[t]
\centering
\includegraphics{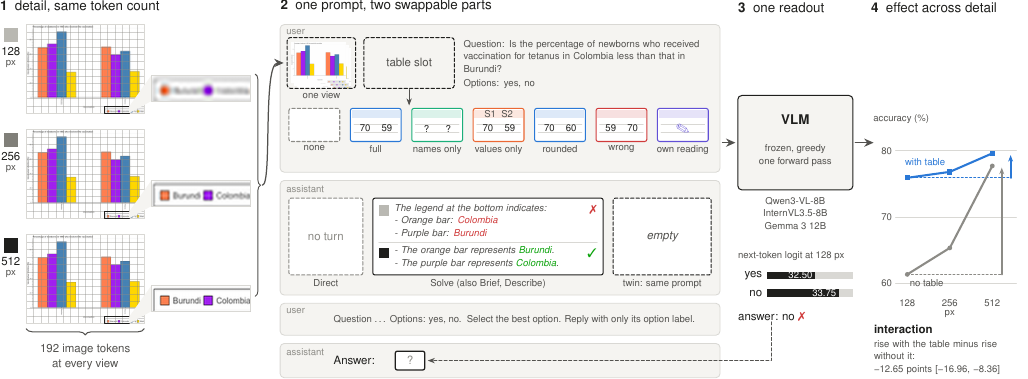}
\caption{The study on one PlotQA question. (1) The three views keep the number of image tokens fixed and change only detail; the legend crops are enlarged. (2) Every condition is the same chat: one view, an optional typed table and an optional generated turn, whose twin keeps the prompt but generates nothing. The Solve excerpts are Qwen3-VL-8B's own text at 128 and 512\,px. (3) A frozen model answers with the larger of its next-token logits for yes and no. (4) We measure how much a condition's effect changes from 128 to 512\,px, here the true table for Qwen3-VL-8B on PlotQA value questions.}
\label{fig:design}
\end{figure*}

\section{Introduction}
Improving the image quality, enabling step-by-step reasoning or providing the model with the chart data in text form (as document systems do with OCR \cite{borchmann2024notes}) can all help a vision-language model answer questions about charts. All three methods increase the compute resources needed during inference. Which is most beneficial will depend on why the model is struggling. If it struggles with reading the chart, providing higher quality images or the chart data should help, whereas if it is struggling with combining the information it has read, a reasoning approach should help.

However, determining which of these methods is the most beneficial can be challenging. Higher quality images usually result in increased numbers of visual tokens. Reasoning will alter the input and also result in generated text. Answers are often evaluated using different parsers. Recent results crossing chain-of-thought with the visual-token budget on Qwen3-VL-8B and InternVL3.5-8B show that, at the higher budget, the benefit gained by reasoning was consistent for one model but decreased for the other \cite{ding2026seethinkuse}. FICO found three different patterns in the benefit gained by reasoning across document resolutions for three models \cite{fico2026}.

A simple question we can ask is whether the image quality helps the model with reasoning or reading. To answer this, we provide all charts with a blurred version with the same number of visual tokens. For all reasoning conditions, we create a twin condition where the prompt is the same but there is no generated text. All answers are evaluated using the same yes/no scorer (Fig.~\ref{fig:design}). We then input the true data table of the chart into the prompt. This tells us what the image quality was helping with. We tested three open models (Qwen3-VL-8B, InternVL3.5-8B and Gemma 3 12B) on PlotQA and ChartBench.

All models saw an improvement due to image quality. For PlotQA value questions, Qwen3-VL-8B saw an increase in accuracy of 16.37 points when increasing the image quality from 128 to 512\,px (without the table), but only a 3.72 point increase with the table (planned interaction \(-12.65\), 95\% CI \([-16.96, -8.36]\)). This was also seen for a second model and ChartBench. With the table, Solve no longer improved with image quality. On PlotQA, only the whole table removed most of the improvement. Providing only the names or values left most of the improvement (Figs.~\ref{fig:teaser} and~\ref{fig:halves}). How much reasoning gained from image quality, compared to answering directly, varied depending on the model and question type.

Contributions:
\begin{itemize}
\item We create a method to separate image quality from the number of visual tokens and reasoning from prompt alteration (Sec.~\ref{sec:design}).
\item We show that image quality helps because the model can read which value goes with which label. Providing the true table removes most of the benefit gained by image quality, and with it reasoning no longer benefits from image quality (Sec.~\ref{sec:table} and Sec.~\ref{sec:ablations}).
\item We quantify how much reasoning benefits from image quality depending on the model and question type (Sec.~\ref{sec:reasoning}).
\end{itemize}

\section{Related Work}
\paragraph{Image detail, tokens and reasoning.}
Increased resolution tends to increase the number of visual tokens. LLaVA-UHD and LLaVA-OneVision subdivide images into slices or crop grids to retain fine detail \cite{guo2024llavauhd,li2024onevision}. Cambrian-1 compares different vision encoders and how features are combined \cite{tong2024cambrian}, and Matryoshka models show that many images need far fewer tokens, whilst documents and OCR require more tokens \cite{cai2025matryoshka}. On the other hand, there are works exploring how loss of detail affects understanding and reasoning. As character size increases, the difference between text extraction and use decreases \cite{shi2026readaloud}. Charts and tables are more affected than documents when corrupted, reasoning does not protect the worst case \cite{cheng2026ocrrobust}, reasoning benefits change between different document resolutions \cite{fico2026}, and chain of thought degrades quicker than direct answers under blur on medical images \cite{wu2026bettereyes}. Resampling and rescaling can cause issues beyond what is visible \cite{lin2026readingright,saxena2026vlmrobustbench}, and reasoning length varies with resolution and number of tokens \cite[App.~D.2]{bae2026distractors}. In these works image detail and number of tokens are generally correlated, and reasoning is done using a new prompt. We apply blurring to the chart, keeping the number of tokens constant, and create twin versions for the reasoning conditions with the same prompt and no generated text.

\paragraph{Test-time compute and where to look.}
Chain-of-thought prompting and zero-shot reasoning can help with multi-step reasoning \cite{kojima2022zeroshot,wei2022cot}. Sampling multiple paths, searching or verifying can improve further depending on the difficulty of the question \cite{setlur2025verification,snell2024scaling,wang2023selfconsistency}. Whilst test-time techniques from LLMs help small VLMs the most, they often hurt performance on perception-focused benchmarks \cite{sammani}. Reasoning models can be distracted by irrelevant visual information more than their base models \cite{sun2026distractions}. Other works have looked at how much to spend or where to look. AVIS samples reasoning with visual token pruning \cite{jeddi2026avis}. VOILA chooses an image fidelity based on the question alone \cite{bhope2026voila}. Ding et al.\ direct extra computation to the failed stage \cite{ding2026seethinkuse}. ViRGo and AdaptVision route to cropped regions of the image \cite{virgo,adaptvision}. We have a different aim and do not choose any particular view or crop. Instead, we look at how the value of single greedy reasoning varies depending on the view.

\paragraph{Text within prompts.}
VLMs tend to follow text within the prompt, even if it conflicts with the image \cite{deng2025wordsvision}. As the chart or image becomes degraded, more reliance is placed upon the conflicting text \cite{barua2026bayesian,ghosh2026whichsource,pan2026arbitration}. If there is conflicting text within a table stating the values being compared, then this can override the chart \cite{anon2026questionspecific}. Providing models with the real chart values helps more than values extracted by the model \cite{tartaglini2025fugu}. On documents, OCR text helps to bridge the gap between low and high resolution \cite{borchmann2024notes}. In these works, text is presented as an alternative source of information conflicting with the image. We present the table as the chart's own data. We test it at every level of detail and separate it into names and values to see which part is doing the work.

\section{Experimental Design}
\label{sec:design}

\begin{figure*}[t]
\centering
\includegraphics{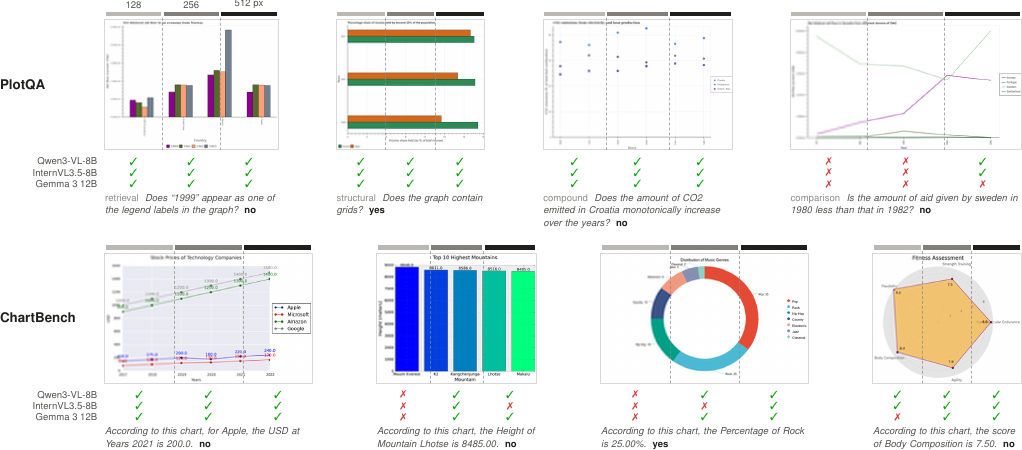}
\caption{Charts from PlotQA (top) and ChartBench (bottom), each drawn in three bands: 128, 256 and 512\,px from left to right. The marks under a band show whether each model's Direct answer at that view is right. Questions and answers are the datasets' own; the charts were chosen for chart type before model answers were looked up.}
\label{fig:gallery}
\end{figure*}

\paragraph{Image detail and models.}
We vary the visible image detail, holding the canvas size constant. All chart images are resized such that the maximum image dimension is 512 px, and image height and width are rounded to nearest multiples of 32. For each degraded condition, we downsample to a maximum dimension of 128 or 256 px, then upscale back to the same canvas (Lanczos both ways; Fig.~\ref{fig:design}, panel 1). We precompute all image views for inference and validate that all models consume an equivalent number of image tokens at each of the 3 resolutions per chart. Fixed versions of Qwen3-VL-8B-Instruct \cite{qwen3vl}, InternVL3.5-8B \cite{wang2025internvl35} and Gemma 3 12B \cite{gemma3} are used, run in bfloat16 and with greedy decoding.

\paragraph{Questions.}
We sample 1,536 native yes/no questions (our new questions) from PlotQA \cite[Sec.~3]{methani2020plotqa} Test V1 \cite{plotqa_release} (examples in Fig.~\ref{fig:gallery}), and collect groups of charts with identical image contents (byte-wise) and/or title/series/series value match. We omit charts with malformed tables and limit to one question per group, with 6 times the count of each question type present in our first panel (the 256 PlotQA questions of an earlier run of this study). Question types comprise text-retrieval questions (is some text on the chart?) and structural questions (layout, such as grid lines or bar direction), along with the 672 value-based questions (comparison \& compound). Both panels contain 10 charts in common. We also rerun all 256 questions of our first panel with our own renderer under both prompt variants. Under the original prompts, we planned to tolerate a difference of at most 1\% in the Direct and twin answers against the published answers (Sec.~\ref{sec:baselines}).

For ChartBench \cite{xu2023chartbench}, we sample 512 statements on non-overlapping charts (one per identical-image group) to be evaluated as a yes/no claim. Table evaluation considers statements with valid tables and comprises 280 questions from the \{value extraction, value comparison, global conception\} set of questions, as well as 83 chart type questions (included as a control, since all values are provided in the table, and the only chart-specific information is representation).

\paragraph{Answering and scoring.}
Direct answers the question, Solve produces a reasoning response followed by answer, Brief produces a short answer and Describe produces a response describing the image, followed by the question. Brief responses are limited to 8 generated tokens, with a budget of 1,024 tokens for Solve / Describe. Twin conditions use the same prelude and answer-evaluation prompt, but do not elicit a model generation (blank assistant turn for Solve / Describe, and ``Answer:'' for Brief, which is the prompt prefix to initiate generation under the original prompts).

The image remains in the context for answer-evaluation. Following a priming ``Answer:'' prompt \cite{li2026cotprefix}, we compare the model's next-token logits for ``\,yes'' and ``\,no'' (note leading space, each corresponding to a single token) and choose the option with higher logit, breaking ties by default order of the labels. The softmax over the two logits gives p(yes), plotted in Fig.~\ref{fig:teaser}. Running times are reported as mean on a fixed set of 64 PlotQA questions at 512\,px, run one at a time for Qwen3-VL-8B: 0.048\,s (Direct) and 8.15\,s (Solve, including generation). Direct with the true table increases the number of text tokens in the prompt to 220 on average from 54 without.

\paragraph{Tables and controls.}
We provide the chart's ground truth annotation table with the question (true table), or the same labels but permuted values (wrong table), evaluated against the original benchmark label. A second wrong condition is the true table of a second chart from a different image group, and versions rounded to one or two significant figures are also provided. Populated cell values are occluded in the ``names'' table and table labels are replaced by generic labels in the ``values'' condition. In ``own reading'', as in \cite{tartaglini2025fugu}, we provide the model-generated table (corresponding image at 128/512\,px) to Direct along with the question image. ``Table + Solve'' provides the true table in the prelude to the Solve condition. For InternVL3.5-8B and Gemma 3 12B, the ``Table + Solve'' and own reading results use the first 512 of our new questions.

In addition, we substitute Solve responses with ``.'' $\times$ the number of generated tokens (not including the EOS token) \cite{lanham2023faithfulness,pfau2024dotbydot} or the response from another question (same image view). Controls for the image comprise an entirely white image, omitting the image, upscaling and downsampling the highest-resolution image, and providing the original smaller-resolution image to Qwen. Finally, we swap the order of yes/no in the final answer-evaluation prompt \cite{liu2024mmbench}.

\section{Statistical Analysis}
\label{sec:estimands}
We compute the accuracy of each condition vs Direct on each question at 512 px, then do the same at 128 px. The interaction (in pp, mean across all eligible questions) is the difference of these two improvements. It is negative if the condition improves less over Direct with the higher-resolution chart.

We carry out an analogous calculation using twin as reference, yielding the interaction of the added generated turn as we increase chart resolution. Their difference is the interaction of twin with Direct. Introducing a generated turn affects prompt content and length, and the text may not capture how the solution was obtained \cite{turpin2023unfaithful}.

For table (before Solve), we use Solve as reference. To quantify the effect of wrong tables, we take the difference between the two resolutions of (true table accuracy minus wrong table accuracy), where a positive interaction implies greater loss for lower chart resolution. Again, we only use the questions that include the relevant table(s).

We report 95\% percentile CIs based on 100,000 resamples of question-chart groups (rng seed 20261104), preserving all charts/views and conditions within each resampled group. We fixed the following question sets and comparisons in advance: Solve interaction and table effects, agreement on the first panel, AUROC on P(yes)-P(no), prompts and rounding differences, re-runs with order reversed, and names/no-names \& values/no-values. All other comparisons are exploratory. With 1,536 questions, the planned Solve test can detect an interaction of about 3.9 points (80\% power).

\section{Results}
\subsection{Baselines}
\label{sec:baselines}
All three models benefit from the chart.

In 53.39\% of our PlotQA questions, the correct answer is ``no'', so always answering ``no'' is correct for those. In the absence of the image, Qwen3-VL-8B has a score of 47.85\%, a blank image gives a score of 67.97\% and the chart at 128\,px gives a score of 77.41\%.

\paragraph{All models benefit from increased detail.}
Going from 128\,px to 512\,px increases the Direct accuracy of Qwen3-VL-8B by 9.83 points (95\% CI \([7.75, 11.98]\)), InternVL3.5-8B by 12.63 (\([10.35, 14.97]\)) and Gemma~3 12B by 8.59 (\([6.45, 10.74]\)) on PlotQA. On ChartBench, accuracy increases by between 8.01 and 12.11 points. Although these tests were not planned, all intervals are well above zero.

When our first panel of 256 questions was run again using the original prompts, 3,005 out of 3,072 cases had the same Direct and twin answers as the first run, so 2.2\% differed, above the 1\% we had planned. A planned rerun of this panel with the questions in reverse order changed 14 of 5,376 answers, 4 of them without a tie.

\subsection{The true table and detail}
\label{sec:table}

\begin{figure}[t]
\centering
\includegraphics[width=\columnwidth]{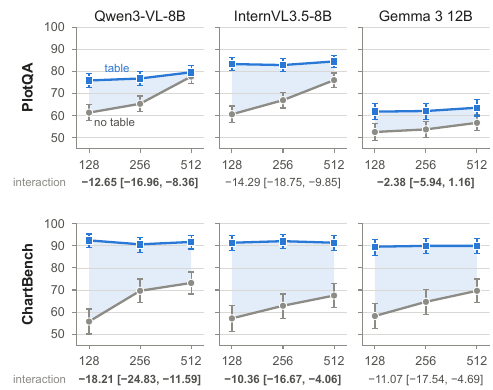}
\caption{Accuracy on value questions without a table (circles) and with the true table in the prompt (squares). The gap narrows as the chart gets sharper. Under each panel is the interaction with its 95\% interval (bold: planned). Bars are 95\% intervals.}
\label{fig:tables}
\end{figure}

\begin{figure}[t]
\centering
\includegraphics[width=\columnwidth]{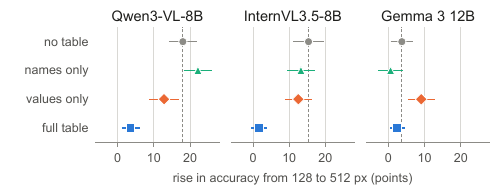}
\caption{Rise in accuracy from 128 to 512\,px on PlotQA value questions with names only, values only or the full table (post hoc); the dashed line is no table. For Qwen3-VL-8B and InternVL3.5-8B, only the full table removes most of the rise.}
\label{fig:halves}
\end{figure}

When the true data table of the chart is provided in the prompt, there is little benefit gained from the fine details on the value questions (Fig.~\ref{fig:tables}).

\paragraph{With the table, detail barely matters.}
When not providing a table the accuracy of Qwen3-VL-8B increased by 16.37 points between 128\,px and 512\,px on the value questions of PlotQA. However, when providing a table the increase was only 3.72 points. The interaction, planned in advance, was \(-12.65\) points (95\% CI \([-16.96, -8.36]\)). Two later runs of this test gave \(-14.29\) and \(-14.43\). On our first panel, the planned test of how well $p(\mathrm{yes}) - p(\mathrm{no})$ separates yes from no answers (AUROC) gave \(-12.57\) points \([-21.84, -3.67]\) for the same table.

\paragraph{The effect holds on a second model and dataset.}
InternVL3.5-8B had an interaction of \(-14.29\) on the PlotQA dataset. All three models had an interaction between \(-18.21\) and \(-10.36\) on the ChartBench dataset (planned for Qwen3-VL-8B and InternVL3.5-8B). None of these confidence intervals included 0. However, Gemma~3 12B had a planned interaction of only \(-2.38\) on the PlotQA dataset. Without a table, this model's accuracy barely increased with more detail.

\paragraph{The change comes from what the table says.}
When a table from a different chart was used, the gain in accuracy from fine details stayed about the same for Qwen3-VL-8B: the interaction for all 1,536 PlotQA questions was \(1.30\) \([-1.43, 4.04]\), compared to \(-7.49\) \([-9.64, -5.34]\) for the true table. For the chart-type questions in ChartBench, the interaction was 11.07 to 18.21 points above that of the value questions. Both checks are descriptive. A wrong table, in turn, cost about as much accuracy against the true table on the blurry chart as on the sharp one: this planned test gave \(-0.45\) \([-3.85, 2.95]\) for Qwen3-VL-8B.

\paragraph{Reasoning does not bring back the improvement from fine details.}
With the table given before Solve, the interaction against Solve without it was \(-17.58\) \([-22.46, -12.70]\) for InternVL3.5-8B and \(-8.40\) \([-13.48, -3.32]\) for Gemma~3 12B. Both of these were planned tests on 512 PlotQA questions of all types. Qwen3-VL-8B had an interaction of \(-15.04\) \([-19.53, -10.55]\) when measured retrospectively on the same questions.

Therefore, for value questions, having a sharper chart lets the models read the label-value pairs that the table provides. Once these have been included in the prompt, there is not much improvement from providing more pixels, whether the model is answering directly or using reasoning.

\subsection{Reasoning and detail}
\label{sec:reasoning}

\begin{figure}[t]
\centering
\includegraphics[width=\columnwidth]{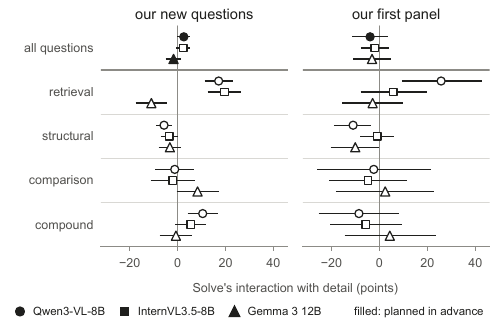}
\caption{Solve's interaction with detail by question type, on our new PlotQA questions and our first panel of 256. Every overall interval includes zero. For Qwen3-VL-8B and InternVL3.5-8B, retrieval and structural questions point in opposite directions.}
\label{fig:solve}
\end{figure}

The effect of detail on reasoning depends on the type of question (Fig.~\ref{fig:solve}).

\paragraph{Overall, the sign is unclear.}
Qwen3-VL-8B had an interaction value of \(2.60\) (95\% CI \([-0.13, 5.34]\)) for our new questions, and \(-3.91\) (95\% CI \([-11.33, 3.52]\)) for our first panel. InternVL3.5-8B and Gemma~3 12B both had 95\% CIs that included 0 for both sets of questions. Three of the 6 tests were planned in advance and none of them had a clear pattern. Three more planned tests on our first panel also included 0: Solve's interaction with our own wording (\(-1.56\) \([-7.81, 4.69]\)) and its interaction in AUROC for Qwen3-VL-8B (\(2.65\) \([-3.32, 8.65]\)) and InternVL3.5-8B (\(4.66\) \([-0.73, 9.86]\)).

\paragraph{On blurry charts, reasoning loses easy answers.}
On retrieval questions, Qwen3-VL-8B had an interaction of \(17.14\) (95\% CI \([11.33, 23.14]\)). However, this is not because Solve performs better at 512\,px, but because it performs worse at 128\,px, as chain of thought does on blurred medical images~\cite{wu2026bettereyes}. At 128\,px, Solve scored 149 of 210 whereas Direct scored 188. At 512\,px, the scores were similar. InternVL3.5-8B showed the same trend, and so did Qwen3-VL-8B on our first panel.

\paragraph{On layout questions, the pattern reverses.}
For structural questions, Qwen3-VL-8B had an interaction of \(-5.66\) (95\% CI \([-8.88, -2.51]\)). Solve performed slightly better than Direct at 128\,px but worse at 512\,px. At 512\,px, Solve scored 584 of 654 compared to Direct's 611.

\paragraph{Gemma~3 12B does not follow this pattern.}
It had a negative interaction value of \(-10.95\) (95\% CI \([-17.49, -4.48]\)) on retrieval questions. This shows that whilst these values are descriptive, the overall value is an average between types of questions that go in opposite directions. Whether detail helps reasoning depends on the model and type of question.

\section{Ablations}
\label{sec:ablations}
Three additional analyses are performed to determine which part of the table is doing the work and to check the design.

\begin{table}[t]
\centering\small
\caption{Qwen3-VL-8B accuracy (\%) on our 1,536 PlotQA questions. A dash marks a condition not run at that view. All rows are descriptive.}
\label{tab:ablation}
\begin{tabular}{lrrr}
\toprule
Condition & 128\,px & 256\,px & 512\,px \\
\midrule
Direct & 77.4 & 80.7 & 87.2 \\
Solve & 74.2 & 80.1 & 86.6 \\
Solve's twin & 76.9 & 79.0 & 84.6 \\
Dots as long as Solve's text & 76.7 & 78.1 & 85.2 \\
Another question's solution & 72.4 & 75.4 & 81.4 \\
\midrule
Brief & 77.3 & 80.2 & 87.6 \\
Brief's twin & 79.6 & 80.8 & 86.4 \\
Describe & 72.8 & 76.3 & 82.6 \\
Describe's twin & 78.4 & 80.1 & 85.0 \\
\midrule
Direct, resampled only & -- & -- & 84.3 \\
Direct, small input & 73.0 & 76.8 & -- \\
Solve, small input & 68.0 & 71.8 & -- \\
\bottomrule
\end{tabular}\par
\vspace{11pt}
\end{table}

\paragraph{Only the full table causes most gain to be lost.}
A table using only half of the true table causes less gain to be lost, with most gain still occurring on value questions in PlotQA between 128\,px and 512\,px (Fig.~\ref{fig:halves}). Qwen3-VL-8B shows a large gain (18.01 points in this later run) when no table is used, and this is 22.17 when only names are used, is reduced to 12.80 when only values are used and is reduced even further to 3.57 when the full table is used. This was an unplanned comparison. However, there were six planned comparisons between the two halves of the table. Using the table with only values removed more gain than the names table for Qwen3-VL-8B (\(-9.38\) \([-14.93, -3.82]\)), but not for InternVL3.5-8B (\(-0.74\) \([-5.39, 3.89]\)). Using the names table instead of the values table resulted in more gain being lost for Gemma~3 12B on retrieval questions (\(-13.33\) \([-19.68, -7.00]\)) but not for Qwen3-VL-8B (\(0.95\) \([-1.36, 3.32]\)). The names table on the sharp chart did not improve accuracy over no table for Qwen3-VL-8B (\(-2.83\) \([-5.74, 0.00]\)) or InternVL3.5-8B (\(-1.64\) \([-4.59, 1.32]\)).

\paragraph{Exact values were not required.}
Rounding the table to one significant figure still caused as much loss in gain as the exact table. Qwen3-VL-8B had a planned difference of \(-0.30\) \([-3.17, 2.60]\). A large amount of the table's work was done by the model reading the sharp chart itself. When typing in this reading with the blurred chart, Qwen3-VL-8B improved accuracy on 128\,px questions (77.41\% to 83.0\%), closer to the sharp chart (87.24\%). InternVL3.5-8B also improved accuracy (72.9\% to 81.1\%) on 512 questions, closer to the sharp chart (85.7\%). Both were post hoc.

\paragraph{The design held up.}
Dots with length equal to Solve's text performed similarly to Solve's twin. However, another question's solution had lower accuracy than Solve at all views (Tab.~\ref{tab:ablation}). The text Solve wrote was important rather than the length. Brief's text only outperformed its twin at 512\,px. Describe's text reduced accuracy compared to its twin at all views (see also~\cite{li2026geass}). Resampling on its own reduced accuracy by 2.93 points at 512\,px, meaning some gain was caused by resampling rather than detail. A small input with fewer image tokens had lower accuracy than the blurred view of the same size. Solve also had more loss than Direct. The answer Solve wrote agreed with the scored answer for 749/751 parsed texts for Qwen3-VL-8B, 755/766 for InternVL3.5-8B and 757/768 for Gemma~3 12B on our first panel. This means the scorer did not hinder Solve. Swapping the yes/no order changed 1.0\% of untied answers for Qwen3-VL-8B and 1.9\% for InternVL3.5-8B.

\section{Discussion}
These models benefit from a clearer chart by being able to see what value corresponds to which label. Once the true table is provided via the prompt, more detail does not provide much additional benefit to the models. The reasoning does not benefit from more detail in one direction. In fact, for two of the models, the reasoning results depended on the type of question. Reasoning lost easy answers about the text of the chart when the chart was blurry, and answers related to the layout of the chart when the chart was clear. Therefore, before paying for a longer generation, it is worth considering if the model can read the chart. If not, then providing a clearer image or providing the data as text should directly address the issue. Providing a typed table will increase the number of tokens in the prompt, but avoids a long generation.

This is also different to studies where the text and image are considered conflicting sources of information, which show that blurry images lead to answers being based on the text \cite{barua2026bayesian,pan2026arbitration}. As the table is provided as the chart data, the penalty of wrong tables did not change measurably with increased detail.

\paragraph{Limitations.}
Each question was only answered once using greedy decoding. The answers were scored a second time with different batch neighbours. For Qwen3-VL-8B, 35 of the 4,608 Direct answers changed (0.76\%). Of these, all but 3 had tied logits, and 15 of them were for the 128\,px chart. Solve's text changed more often. For InternVL3.5-8B, 271 of the 1,024 texts changed. For Gemma~3 12B, 277 of the 1,024 changed. Three open models (8B to 12B) were tested on yes/no questions from two different chart datasets. No sampling or thinking models were used. Blurring is not the same as a smaller input. For Qwen3-VL-8B, resampling alone led to a loss of 2.93 points in Direct accuracy at 512\,px. Most of the retrieval questions in PlotQA have an answer of ``no'' (202/210). Providing a table as an unverified source may have different results. InternVL2.5 lists PlotQA in its training data \cite{chen2024internvl25}. This means that InternVL3.5-8B has likely seen the training split for PlotQA. The Qwen3-VL report does not state if PlotQA was used \cite{qwen3vl}. The splitting of names and values and the analysis of own reading were done post hoc.

%
%
%
%
%
%
%
%
%
%
\section*{Figure Credits}
Figures~\ref{fig:teaser}--\ref{fig:gallery} adapt charts from PlotQA Test V1 by Nitesh Methani, Pritha Ganguly, Mitesh M.~Khapra and Pratyush Kumar~\cite{methani2020plotqa,plotqa_release}, under \href{https://creativecommons.org/licenses/by/4.0/}{CC BY 4.0}. The bottom row of Fig.~\ref{fig:gallery} uses charts from the \href{https://huggingface.co/datasets/SincereX/ChartBench/tree/51b61313de59e800696b2bf9775c3fae17e12bcb}{ChartBench dataset} by Xu et al.~\cite{xu2023chartbench}. We composited the images on white, resized them with Lanczos resampling, and enlarged legend crops or combined vertical bands across views as shown.

\section*{LLM Usage Statement}
We have used GPT 6 and Claude Opus with software code generation, plotting script generation and for diagrams and visualization scripts. All implemented experiments, decisions and numerical results were controlled and verified by the authors. The authors bear the responsibility for the correctness and integrity of this work.

\end{document}